\pdfoutput=1
\documentclass[sigconf,10pt,nonacm,balance=false]{acmart}

\AtBeginDocument{%
  }

\setcopyright{none}
\copyrightyear{2027}
\acmYear{2027}

\graphicspath{ {./images/} }

\usepackage{subfigure}
\usepackage{tabularx}
\usepackage{diagbox}
\usepackage{array}
\usepackage{booktabs}
\usepackage{multirow}
\usepackage{makecell}
\usepackage{pifont}
\usepackage{enumitem}
\usepackage{xspace}
\newcommand{\sys}{mmHarness\xspace}
\newcommand{\bench}{mmHourQA\xspace}

\usepackage[table,xcdraw]{xcolor}

\newcommand{\cmark}{\ding{51}}
\newcommand{\xmark}{\ding{55}}
\newcommand{\parahead}[1]{\vspace*{2.5pt plus 2pt minus 2pt}\noindent
  {\bfseries #1}}

\begin{document}

\title{Harnessing mmWave Language Models to Reason over Long-Horizon Human Behavior}

\author{
  {\fontsize{11}{13}\selectfont
  Duo~Zhang\textsuperscript{1,*},
  Zhehui~Yin\textsuperscript{2,*},
  Jianyu~Sun\textsuperscript{2},
  Zheyan~Li\textsuperscript{2},
  Xusheng~Zhang\textsuperscript{2},
  Hongliu~Yang\textsuperscript{2},
  \\
  Zhaoxin~Chang\textsuperscript{3},
  Yaxiong~Xie\textsuperscript{4},
  Haotong~Qin\textsuperscript{5},
  Tommaso~Polonelli\textsuperscript{1},
  Daqing~Zhang\textsuperscript{2,3,\dag},
  Michele~Magno\textsuperscript{1}
  }
  \\[-0.1em]
  {\fontsize{8.5}{10}\selectfont
    \textsuperscript{1}ETH~Zurich \quad
    \textsuperscript{2}Peking~University \quad
    \textsuperscript{3}Institut~Polytechnique~de~Paris \quad
    \textsuperscript{4}University~at~Buffalo \quad
    \textsuperscript{5}The~Hong~Kong~Polytechnic~University
  }
    \\[-0.3em]
  {\fontsize{8}{9.5}\selectfont
    \{duo.zhang, tommaso.polonelli, michele.magno\}@pbl.ee.ethz.ch, \ \{yinzhehui, lizheyan26, zhangxusheng, Hongliu\_yang\}@stu.pku.edu.cn,
  }
  \\[-0.45em]
    {\fontsize{8}{9.5}\selectfont
    jys62544@gmail.com, \ zhaoxin.chang@telecom-sudparis.eu, \ yaxiongx@buffalo.edu, \ haotong.qin@polyu.edu.hk, \ dqzhang@sei.pku.edu.cn
  }
  \\[-0.5em]\mbox{}
}

  \makeatletter
  \def\authors{Duo Zhang, Zhehui Yin, Jianyu Sun, Zheyan Li, Xusheng Zhang, Hongliu Yang, Zhaoxin Chang, Yaxiong Xie, Haotong Qin, Tommaso Polonelli, Daqing Zhang and Michele Magno}
  \makeatother

\renewcommand{\shortauthors}{Zhang et al.}

\begin{abstract}
Long-term human behavior understanding is essential for healthcare and smart homes. Millimeter-wave (mmWave) language models (mmWave LMs) enable privacy-preserving human understanding, but only over a few seconds.
We present mmHarness, a harness that enables small LLM agents to reason about human behavior over hours of mmWave radar data. Our key insight is that an hour-scale question decomposes into second-scale perception and exact computation over time. mmHarness moves this computation out of the LLM: a layered memory organizes what the mmWave LM perceives in short windows, and grounded tools compute answers from it and look again when needed, leaving the agent LLM only to plan. For privacy, the agent LLM must be small enough to run at home so that no data leaves it, but small models plan poorly out of the box; we therefore distill the planning policy of a large LLM into agent LLMs of 2B, 4B, and 9B parameters. We also build mmHourQA, the first benchmark for hour-scale mmWave reasoning, with 110 sequences from 19 subjects. Across model sizes, mmHarness outperforms long-context prompting, retrieval-augmented generation, and a generic agent by 21--37 points in single-turn accuracy, and even the 2B agent matches a cloud LLM that reads the full record. A real 24-hour recording shows its potential for continuous monitoring.

\smallskip\noindent\textbf{Project:} \href{https://duo-zhang-sensing.github.io/mmHarness/}{\textcolor{ACMDarkBlue}{https://duo-zhang-sensing.github.io/mmHarness/}}
\end{abstract}

\maketitle
{\let\thefootnote\relax\footnotetext{\textsuperscript{*}Equal contribution. \quad \textsuperscript{\dag}Corresponding author.}}

\section{Introduction}
\label{sec:intro}
The meaning of human behavior at home often lies not in a single action, but in how actions add up over hours. Walking to the kitchen once is routine, but returning ten times within an hour may reflect the repetitive behavior common in Alzheimer's disease~\cite{polin2023repetitive}. Knowing that a person is sitting says little about their mobility; how long they stay seated and how often they get up says much more~\cite{sardinha2015breaking}. Applications in healthcare~\cite{ha2020contactless,ji2026physical}, assisted living~\cite{lyu2024statistical}, and smart homes~\cite{wang2014eyes,zhang2026tap3d} therefore need to follow a person continuously, often in private spaces such as bedrooms~\cite{yang2026mmbed} and bathrooms~\cite{zhang2024waffle}, where cameras are unwelcome. Millimeter-wave (mmWave) radar fits this setting: it captures human motion without recording visual appearance~\cite{xue2021mmmesh,kong2022m3track}, and its large bandwidth provides the spatial resolution to resolve fine-grained movements~\cite{jiang2020mmvib,ma2025mmet}.

\begin{figure}[t]
  \centering
  \includegraphics[width=\columnwidth]{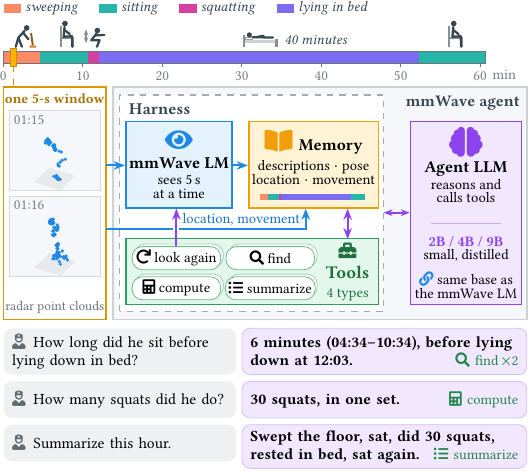}
\caption{Existing mmWave LMs perceive only seconds of data.
mmHarness, the first mmWave sensing harness for hour-scale reasoning, lets small LLM agents understand long-term human behavior. \href{https://youtu.be/Rvm3oJtYLPk}{\textcolor{blue}{Demo video}}.}
  \label{fig:overview}
  \Description{An hour of one person's activity as a colored timeline: sweeping, sitting, squatting, 40 minutes lying in bed, and sitting again. Below, 5-second radar point clouds enter a harness of an mmWave LM, a memory, and four types of tools, which a small agent LLM calls. Three example questions are answered with a duration, a count of squats, and a summary of the hour.}
\end{figure}

Over the past decade, mmWave human sensing has advanced from point cloud generation~\cite{prabhakara2023radarhd,yang2025spatial,yang2026bridging,yang2026omnipc} and 3D pose estimation~\cite{xue2022m4esh,xue2023towards} to activity recognition~\cite{zhang2022synthesized,singh2019radhar}, and it is now turning to language. mmWave language models (mmWave LMs) connect a radar encoder to an LLM, so that the model describes human motion in natural language and, in some systems, answers questions about it~\cite{lai2026radarllm,yan2026llm,yan2025mmexpert,zhou2026holollm,guo2026mmlm,zhang2026teaching}. All of them, however, interpret only a few seconds of radar data at a time (Table~\ref{tab:compare}). Our prior work mmMind~\cite{zhang2026teaching}, for example, operates on 5-second windows, so it can tell that a person is sitting, but not how long they have sat this afternoon.

Two routes lead to longer horizons.
The first extends the mmWave LM itself to hours of input. This route does not scale. mmMind, for example, uses one token per radar frame, so a 5-second clip at 15~fps takes 75 tokens. An hour takes 54k tokens, and a day takes 1.3M, five times the 256k-token context window of small Qwen3.5 models~\cite{qwen35blog}. Moreover, no dataset pairs hours of radar data with text.
The second is a cascade: the mmWave LM describes every short window, and an LLM reasons over the descriptions. We follow this route. It keeps perception short and leaves the long reasoning to the LLM, so the mmWave LM needs no hour-long training data and runs at the scale it was trained on.

The naive form of this cascade, however, in which the LLM reads all the descriptions, works only with a large cloud LLM. In our measurements (\S\ref{sec:motivation}), DeepSeek-V4.1-Flash~\cite{xu2026deepseek} answers 85.9\% of the single-turn questions in our benchmark this way, whereas a 4B model answers only 65.5\%, with 38.5\% on durations and 47.6\% on counts, since LLMs are unreliable at counting and arithmetic over long inputs~\cite{dziri2023faith,hsieh2024ruler}; retrieval-augmented generation (RAG)~\cite{lewis2020retrieval} lowers its accuracy further. Reading everything is also wasteful: every question costs the whole record, 14.3k tokens on average, even when it concerns only a few seconds. A cloud LLM, in turn, fits the home poorly: it receives a running account of a person's life at home, which gives up the privacy that motivates radar in the first place. \emph{Home monitoring instead calls for a small model that runs on local hardware, responds quickly, and keeps the data at home}~\cite{huang2026towards}.
We therefore ask: \emph{how can a cascade reason over hours of radar data with only a small model that runs entirely in the home?}

We answer with mmHarness, the first mmWave sensing harness that enables small LLM agents to reason about human behavior over hours of radar data. Our key insight is that \emph{an hour-scale question decomposes into second-scale perception and exact computation over time}. What happened in each few seconds is what a short-window mmWave LM already perceives; how these moments add up (how long, how often, in what order) is computation over a timeline, which code does exactly and an LLM does poorly. A naive cascade leaves this computation to the LLM, as reading. We move it into a memory and tools, leaving the LLM only to plan which lookups and computations a question needs. A 2B model can learn this, at a cost that does not grow with the record.

People recall their day in the same way: asked how many times they went to the kitchen, they recall each trip and count, and replay a single moment only when asked how exactly they tripped on the stairs. In \sys{}, an mmWave LM perceives the radar stream a few seconds at a time, and a persistent memory keeps what it perceives. When a question arrives, a small general-purpose LLM, the \emph{agent LLM}, calls tools on the memory, and asks the mmWave LM to look again where a detail is missing. The mmWave LM, the memory, and the tools form a \emph{harness} around the agent LLM, and we call the resulting system an \emph{mmWave agent} (Fig.~\ref{fig:overview}).

Agents with memory and tools already handle hour-long videos~\cite{wang2024videoagent,fan2024videoagent}. Applied to radar as is, such a generic agent answers only 50.0\% of our questions at 2B and 79.8\% with a large cloud LLM (\S\ref{sec:eval-overall}): radar is unlike text and images, and the agent LLM is small. We address this with three designs: the memory, the tools, and the way the agent LLM uses them.

\begin{table}[t]
  \centering
  \caption{Comparison with related work.}
  \label{tab:compare}
  \footnotesize
  \setlength{\tabcolsep}{1.7pt}
  \renewcommand{\arraystretch}{1.15}
  \setlength{\heavyrulewidth}{0.9pt}
  \setlength{\lightrulewidth}{0.45pt}
  \setlength{\cmidrulewidth}{0.45pt}
  \newcommand{\no}{\textcolor{black!60}{\xmark}}
  \begin{tabular}{l ccc >{\hspace{2pt}}c cc >{\hspace{2pt}}c}
    \toprule
    & \multicolumn{3}{c}{\textbf{Language}} & \multicolumn{3}{c}{\hspace{2pt}\textbf{Agentic}} & \\
    \cmidrule(lr){2-4}\cmidrule(l{4pt}r){5-7}
    \textbf{System} & Caption & QA & Multi-turn & Agent & Memory & Tools & Span \\
    \midrule
    mmCLIP~\cite{cao2024mmclip}       & \no    & \no    & \no    & \no    & \no    & \no    & sec. \\
    RadarLLM~\cite{lai2026radarllm}   & \cmark & \no    & \no    & \no    & \no    & \no    & sec. \\
    mmExpert~\cite{yan2026llm}        & \cmark & \cmark & \no    & \no    & \no    & \no    & sec. \\
    HoloLLM~\cite{zhou2026holollm}    & \cmark & \cmark & \no    & \no    & \no    & \no    & sec. \\
    RAGent~\cite{han2026ragent}       & \no    & \no    & \no    & \cmark & \no    & \no    & sec. \\
    RadarAgent~\cite{he2026radaragent} & \cmark & \no   & \no    & \cmark & \no    & \cmark & sec. \\
    mmLM~\cite{guo2026mmlm}           & \cmark & \no    & \no    & \no    & \no    & \no    & sec. \\
    Shin et al.~\cite{shin2026can}    & \no    & \cmark & \no    & \no    & \no    & \no    & sec. \\
    mmMind~\cite{zhang2026teaching}   & \cmark & \cmark & \cmark & \no    & \no    & \no    & sec. \\
    \specialrule{\lightrulewidth}{2pt}{0pt}
    \rowcolor[HTML]{FFF4D9}
    \rule[-1.1ex]{0pt}{3.5ex}\textbf{\sys{}} & \cmark & \cmark & \cmark & \cmark & \cmark & \cmark & \textbf{hour} \\
    \specialrule{\heavyrulewidth}{0pt}{0pt}
  \end{tabular}
\end{table}

\noindent\textbf{Layered radar memory.}
The agent LLM cannot read radar data, so the memory decides what it can know. For each window, we have three observations: the point cloud, the description from our mmWave LM (an improved mmMind~\cite{zhang2026teaching}), and the body pose its encoder outputs as a by-product. They carry complementary spatial, semantic, and kinematic information but differ in reliability, and none is \emph{compact} enough to cover hours, \emph{precise} enough to time events, and \emph{reliable} enough to trust. We therefore keep three layers. The bottom layer keeps every observation as a record. The middle layer builds a state of the person for every second, taking each attribute from its most reliable source: location from the point cloud, posture and motion from the pose, and actions from the description. The top layer indexes events, such as falls, with exact timestamps. Every question thus starts from a compact view of the hours, and goes down to the states or the records only when it needs detail.

\noindent\textbf{Grounded tools.}
Many questions hinge on exact quantities: how long a person sat, how far they walked, how many squats they did. LLMs are unreliable at such numbers~\cite{gao2023pal} and miss details in long contexts~\cite{liu2024lost}. Rather than leaving these quantities to the agent LLM, we give it tools that compute them from the memory and the radar data. \emph{Find} tools locate states and events in time, \emph{Compute} tools measure distances, count repeated movements, and track body orientation, and a \emph{Summarize} tool condenses hours of behavior into a short timeline. When the memory lacks a detail, a \emph{Look again} tool cuts the radar data around that moment and asks the mmWave LM a targeted question. Each tool returns a structured result, and when the data holds no answer, it says so plainly, so that a small model does not mistake it for its own error and retry.

\noindent\textbf{Policy distillation.}
The memory and tools help only if the agent LLM uses them well. At each step, it decides which tool to call, over which time span, and whether to look further or to answer; we call this decision-making its \emph{policy}. A large LLM can use tools from their descriptions~\cite{patil2025berkeley} and follows a good policy once a prompt spells it out, but a small one does not. Given the same tools, a 2B model answers only 52\% of the multi-step questions, against 93\% for the large LLM: it answers before gathering the evidence a question needs, or calls tools aimlessly until it runs out of steps (\S\ref{sec:eval}). We therefore use the large LLM as a teacher and distill its policy into small models of 2B, 4B, and 9B parameters. We train each on the teacher's correct trajectories over the memory built by the mmWave LM of the same size, so that it learns when to look again given its own perception.

Training and evaluating such a system requires radar data that spans hours, with questions that cover the full duration, but existing mmWave datasets with language annotations contain only short clips. We therefore build mmHourQA, \emph{the first benchmark for hour-scale reasoning over mmWave radar data}. It contains 110 sequences from 19 subjects, 60 hours in total and up to 85 minutes each, with single-turn, multi-turn, and open-ended questions about when, how long, and how often things happen and what the person does. Its training set supplies the trajectories for policy distillation, and its test set holds six subjects that the agent LLM never sees in training.

We implement \sys{} on commercial 4T4R radars at 60 and 77\,GHz. We run the mmWave LM and the agent LLM as two LoRA adapters~\cite{hu2021lora} on one Qwen3.5 base~\cite{qwen35blog}, so that one small model serves both. We use DeepSeek-V4.1-Flash only offline, as the teacher for distillation; the deployed system never calls it. On \bench{}, even the 2B system answers 87.1\% of the single-turn questions, on par with the 85.9\% that the teacher reaches by reading the full record. Against the same small models without the harness, \sys{} beats long-context prompting, RAG, and the generic agent by 21--37 points at every size, and at 2B it reads 17$\times$ less of the memory than long-context. The 2B system runs on a laptop GPU with 8\,GB of memory: it needs 3.2\,GB, answers a question in 3.6\,s, and processes radar data six times faster than real time. In two case studies, \sys{} measures daily activity and exercise totals within a 7\% relative error, and on a 24-hour real recording, the resident's state in its memory agrees with the video for 95.4\% of the day.
In summary, we make the following contributions:
\begin{itemize}[leftmargin=*, topsep=2pt, itemsep=2pt]
    \item We present mmHarness, the first mmWave sensing harness that enables small LLM agents on local hardware to reason about human behavior over hours of radar data.
    \item We design an mmWave-specific harness: a layered memory organizes what the radar senses, grounded tools compute answers from it and look again when needed, and policy distillation teaches small agent LLMs to use both.
    \item We build mmHourQA, the first benchmark for hour-scale reasoning over mmWave data. On it, even a 2B agent LLM with mmHarness matches a large cloud LLM that reads the full record, while running on a laptop GPU; two case studies further show its practicality. \textbf{We will release the code and mmHourQA upon publication.} A demo video is available at \href{https://youtu.be/Rvm3oJtYLPk}{\textcolor{ACMDarkBlue}{https://youtu.be/Rvm3oJtYLPk}}.
\end{itemize}

\section{Background and Motivation}

\subsection{mmWave Language Models}
\label{sec:mmlm}

An mmWave radar senses motion through reflections, which can be represented as heatmaps or point clouds. We use point clouds: each frame holds tens to hundreds of points, each with a 3D position and radial velocity. They are compact and trace the body's geometry, enabling 3D pose estimation~\cite{zhang2026mupose}. To address their usual sparsity and multipath ghosts, we build on our prior work, ETCM-CFAR~\cite{yang2025spatial} and PathClean~\cite{zhang2026pathclean}, yielding dense, clean point clouds.

\begin{figure}[h]
  \centering
  \includegraphics[width=\columnwidth]{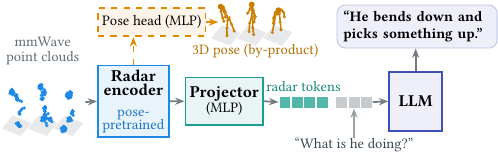}
  \caption{The mmWave LM adopted by \sys{}.}
  \label{fig:mmlm}
  \Description{Radar point clouds pass through a pose-pretrained radar encoder, a projector, and an LLM, which answers a question; a pose head also outputs 3D skeletons.}
\end{figure}

Prior work links radar with language through contrastive alignment~\cite{cao2024mmclip}, LLMs that read serialized point clouds~\cite{shin2026can}, or mmWave LMs that pair a radar encoder with an LLM~\cite{lai2026radarllm, yan2026llm, zhou2026holollm, guo2026mmlm, zhang2026teaching}.
\sys{} adopts our prior work mmMind~\cite{zhang2026teaching} (Fig.~\ref{fig:mmlm}): a radar encoder turns each frame of a few-second window into a feature, a projector maps it into the LLM's embedding space, and the LLM answers in words. mmMind is trained entirely on real radar recordings, and its encoder is pretrained through 3D pose estimation. This grounds its features in body geometry, enabling fine-grained descriptions and complex question answering. As a by-product, the encoder's pose head also outputs a skeleton for every frame.

All these systems interpret only a few seconds at a time (Table~\ref{tab:compare}), and hour-long recordings paired with text are too scarce to train them on longer inputs. Even the agentic systems work on clips of seconds and keep no memory across them: RAGent~\cite{han2026ragent} classifies the activity in a clip, and RadarAgent~\cite{he2026radaragent} calls radar-processing tools to caption one and is evaluated only on simulated radar data.

\subsection{Agents and Harnesses}
\label{sec:agent}

An LLM agent solves a task in multiple steps: it reasons about what to do next, acts through tools, and uses their results to decide its next step~\cite{yao2022react,schick2023toolformer}. An agent thus consists of a model and a harness. The model makes the decisions, and the harness provides everything else: a memory of past context, the tools the model can call, and the loop that executes these calls and returns their results. Such agents have matured in domains such as code~\cite{yang2024swe}, web navigation~\cite{zhou2024webarena}, and documents~\cite{packer2023memgpt}, and have recently been extended to videos~\cite{wang2024videoagent}.

mmWave radar poses a different challenge: the agent LLM cannot read it directly and sees only what other components extract from it, chiefly the mmWave LM's descriptions, each covering a few seconds and varying in reliability. Since feeding hours of radar into an mmWave LM is not viable (\S\ref{sec:intro}), a natural alternative is a cascade: the mmWave LM describes every short window, and the agent LLM reasons over all the descriptions. We next examine whether such a cascade works with a small agent LLM that can run in the home.

\subsection{A Motivating Study}
\label{sec:motivation}

\begin{figure}[t]
  \centering
  \includegraphics[width=\columnwidth]{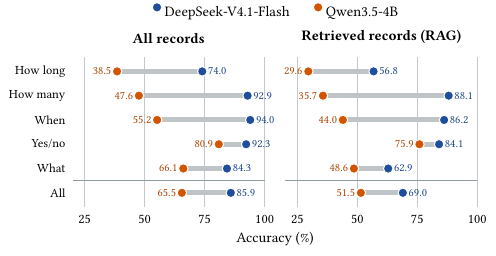}
  \caption{Cascade accuracy by question type, reading all records (left) or 20 retrieved lines (right).}
  \label{fig:motivation}
  \Description{Dumbbell charts of accuracy per question type for DeepSeek-V4.1-Flash and Qwen3.5-4B. With all record lines, the 4B model falls far behind on how long, how many and when questions; with retrieved lines, both models are lower on every question type.}
\end{figure}

We run the cascade on the test split of mmHourQA (\S\ref{sec:bench}), 1,587 questions over 50 sequences. Each 5-second window becomes one line, the 4B mmWave LM's description with the posture and location, and the agent LLM, the small Qwen3.5-4B or the large DeepSeek-V4.1-Flash for reference, reads either all lines or the 20 most relevant ones (RAG). Fig.~\ref{fig:motivation} shows accuracy by question type.

\textbf{Answers derived across the record fail.} With all lines, the 4B model answers yes/no questions well (80.9\%) but not how long (38.5\%), how many times (47.6\%), or when (55.2\%), which require finding every relevant line and combining them. Even Flash is weakest on durations (74.0\%).

\textbf{Retrieval does not help.} RAG shortens the input but misses evidence scattered across the record, lowering accuracy on every question type (4B: 51.5\%; Flash: 69.0\%). The loss grows with record length: Flash drops from 83.6\% on the shortest quarter of records to 55.9\% on the longest.

Only a large cloud LLM that rereads the whole record avoids the worst failures, and it still errs on durations. Running on a small model in the home calls for a harness: a \emph{memory} that organizes what the mmWave LM perceives so the agent LLM looks up only what a question needs, \emph{tools} that compute durations, counts, and times exactly, and \emph{policy distillation} that teaches the small agent LLM to use both.

\begin{figure*}[t]
  \centering
  \includegraphics[width=\textwidth]{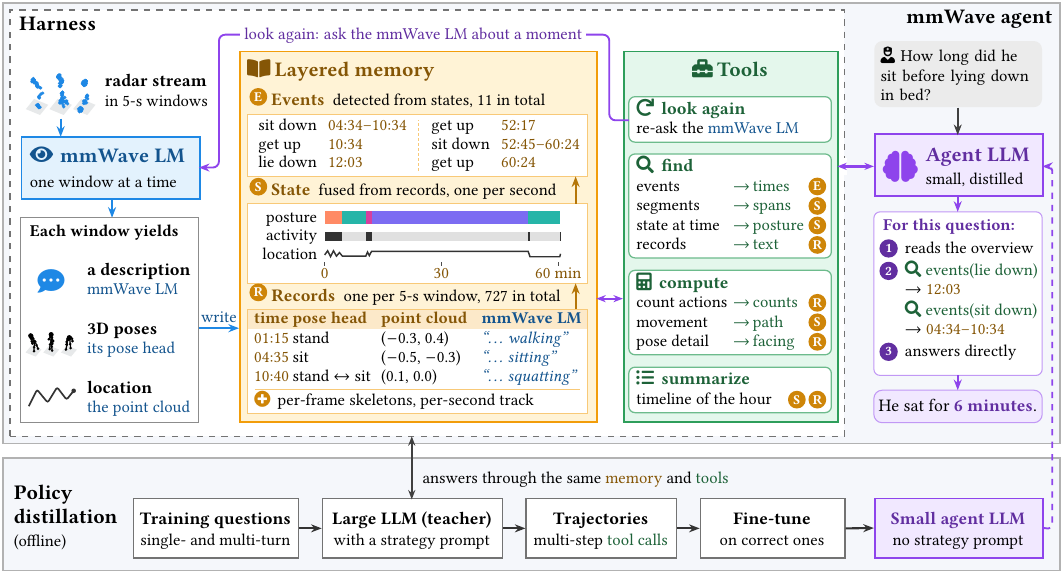}
  \caption{Architecture of \sys{}, with the hour of Fig.~\ref{fig:overview} as the example. Top: the mmWave LM writes what it perceives in each window into a layered memory; tools read the memory and return structured results; the agent LLM decides which tools to call. Bottom: the agent LLM learns this policy from a large LLM.}
  \label{fig:arch}
  \Description{Block diagram. Radar windows pass through the mmWave LM into a three-layer memory of records, per-second states and events. Four types of tools read the memory. An agent LLM calls the tools to answer a question. A strip at the bottom shows policy distillation from a large LLM into the small agent LLM.}
\end{figure*}

\section{\sys{} Design}
\label{sec:design}

In \sys{}, the mmWave LM perceives a few seconds at a time, its outputs accumulate in a memory, and the agent LLM queries this memory through tools. We give an overview (\S\ref{sec:overview}), then detail the memory (\S\ref{sec:memory}), the tools (\S\ref{sec:tools}), and policy distillation (\S\ref{sec:distill}).

\subsection{Overview}
\label{sec:overview}

An agent consists of a model and a harness (\S\ref{sec:agent}). In \sys{}, the model is the agent LLM, and the harness, the dashed box in Fig.~\ref{fig:arch}, holds the mmWave LM, a layered memory, tools, and the loop that runs them. The harness includes a perception model because the LLM cannot read radar: the mmWave LM turns each window into text and pose, the memory organizes these outputs over time, and the tools look up and compute over the memory. The agent LLM only decides which tool to call and when to answer. We keep the two models separate in design so that either can be replaced independently; in deployment, they can be merged into one (\S\ref{sec:eval-efficiency}).
Data flows through \sys{} along two paths:

  \parahead{Write path.} As radar streams in, \sys{} cuts it into 5-second windows. For each window, the mmWave LM writes a description, its pose head outputs the 3D pose of every frame, and the point cloud gives the location. The memory stores them as a record, fuses records into a per-second state, and detects events such as sitting down or falling (\S\ref{sec:memory}). This path runs continuously, without the agent LLM.

    \parahead{Read path.} When a question arrives, the agent LLM sees only a short overview of the memory, which lists the length of the record, the long posture periods, and any detected fall, and then calls tools. Each tool reads the memory and returns a structured result, such as a time, a span, or a count (\S\ref{sec:tools}). If the memory lacks a detail, the look-again tool sends those seconds of radar back to the mmWave LM with a targeted question. For the question in Fig.~\ref{fig:arch}, \emph{``How long did he sit before lying down in bed?''}, the agent LLM asks the event tool when he lay down (12:03) and when he sat before that (04:34--10:34), and answers six minutes without reading any of the 727 records.

Which tools to call, and in what order, is the agent LLM's \emph{policy}. A large LLM follows a good policy when given a strategy prompt, but a small one follows it unreliably. We therefore let a large LLM answer training questions through the same harness, and fine-tune the small agent LLM on its correct trajectories (bottom of Fig.~\ref{fig:arch}, \S\ref{sec:distill}).

\subsection{Layered Radar Memory}
\label{sec:memory}

\begin{figure}[t]
  \centering
  \includegraphics[width=\columnwidth]{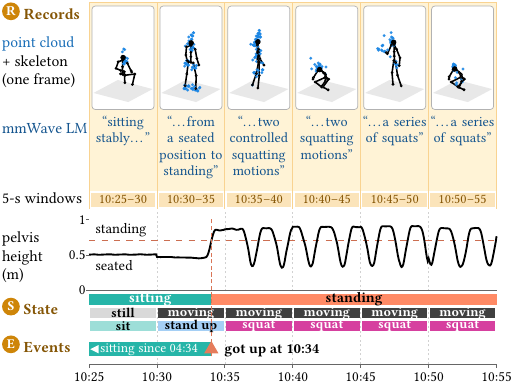}
  \caption{Memory built from an mmWave stream.}
  \label{fig:memory}
  \Description{Six columns, one per 5-second window from 10:25 to 10:55. Each shows a radar point cloud with a skeleton and a quoted description: sitting, rising to standing, then squats. Below, the pelvis height stays at 0.5 m while seated, rises to 0.9 m, then oscillates with each squat. State bars show sitting then standing, still then moving, and walk then squat. An event marks getting up at 10:34.}
\end{figure}

For each 5-second window $w_i$, \sys{} has three observations: the radar point cloud $P_i$, the 3D pose $J_i$ that the pose head estimates for every frame, and a one-sentence description $d_i$ from the mmWave LM. The example hour (60.6 minutes) yields 727 such windows. Different questions need different things from them. ``How long did he sit?'' needs a timeline on which durations can be counted, ``When did he fall?'' needs the fall to be found directly, and ``How did he get up?'' needs the original observations of that moment. A flat log of descriptions serves none of these well (\S\ref{sec:motivation}), so we keep three layers, each derived from the one below (Fig.~\ref{fig:memory}).

\textbf{Records} keep the observations of each window, $r_i = (P_i, J_i, d_i)$, as they are. They are the only layer that keeps the mmWave LM's words. Consecutive still windows are merged when shown to the agent LLM, so a long rest takes only a few lines.

\textbf{State} turns the records into one entry per second $t$. Each field is taken from the observation that gives it most reliably:
\begin{equation}
  s_t = \Big(\rho\big(J_t; \bar z\big),\ m\big(J_{i(t)}\big),\ \alpha\big(d_{i(t)}\big),\ x\big(P_t\big)\Big),
  \label{eq:state}
\end{equation}
where $J_t$ and $P_t$ are the pose and points of the frames in second $t$, $i(t)$ is the window that contains it, and $\bar z$ is the person's standing height, estimated from the highest pelvis positions in the sequence. The posture $\rho$ comes from the pose, using the pelvis height and the trunk tilt. Heights are divided by $\bar z$, so one rule fits people of any height and separates lying in bed from lying on the floor, which the descriptions often cannot. Whether the person is moving, $m$, comes from how much the skeleton moves in the window; the action $\alpha$ comes from keywords in the description; and the location $x$ comes from the point cloud. A posture change shorter than a few seconds is treated as jitter, so during squats the posture stays standing and the squats appear as the action.

\textbf{Events} cover sitting, lying, being on the floor, getting up, and falls. Sitting, lying, and on-floor events are the maximal intervals on which the state meets a condition:
\begin{equation}
  \mathcal{E}_\kappa = \big\{ [t_s, t_e) \,:\, \phi_\kappa(s_t)\ \forall t \in [t_s, t_e),\ t_e - t_s \ge T_\kappa \big\},
  \label{eq:event}
\end{equation}
where $\phi_\kappa$ tests the state for event type $\kappa$ and $T_\kappa$ is its minimum duration. A sitting event, for example, is a stretch of at least 20 seconds whose posture is sitting, and getting up is its end. Falls are detected separately, as a sharp drop of the pelvis followed by staying on the floor, which catches falls the descriptions miss. Each event carries exact start and end times. The example hour has 11 events against 3,635 states, so the agent LLM starts from an overview of the events and goes down to states or records only when it needs to.

States and events are computed by deterministic rules with hand-set thresholds (Appendix~\ref{app:rules}), not by a learned model. Whatever the rules do not capture stays in the records, where the agent LLM can read it or look again.

\subsection{Grounded Tools}
\label{sec:tools}
The memory preserves sensing evidence, but deriving answers often requires precise computation beyond the capabilities of LLMs (\S\ref{sec:motivation}).
\sys{} therefore equips the agent LLM with grounded tools to retrieve, compute, and re-examine radar evidence on demand (Table~\ref{tab:tools}).

\textbf{Find.} Most questions about an hour ask when, how long, or how often, and these tools answer them from the state and events. The segment tool takes a condition $\phi$ on the state, such as a posture, and a time range. It returns the spans where $\phi$ holds, found as in Eq.~\eqref{eq:event} with an optional minimum duration, and their total duration
\begin{equation}
  D_\phi(t_0, t_1) = \sum_{t = t_0}^{t_1 - 1} \mathbf{1}\big[\phi(s_t)\big].
  \label{eq:duration}
\end{equation}
Since the state has one entry per second, a duration is a count of seconds, and the agent LLM never adds up times itself. The state tool returns the state at a moment and since when, the event tool lists events of a kind, and the record tool returns the records of a range for details that only the descriptions hold.

\textbf{Compute.} A description says ``a series of squats'' but not how many, and rarely which way the person turned. These tools work on the per-frame pose and the point cloud instead. The count tool treats a repetition as one excursion of a skeleton signal $g$, that is, a maximal interval $I$ on which $g$ stays below an entry level $\gamma$:
\begin{equation}
  \mathcal{R}_g = \big\{ I : \max g(I) < \gamma,\ \min g(I) \le \delta,\ |I| \in \Lambda \big\},
  \label{eq:rep}
\end{equation}
where $g(I)$ denotes the values of the per-frame signal $g$ on $I$, $\delta$ is the depth a real repetition must reach, and $\Lambda$ the range of its plausible durations. The signal $g$ is the pelvis height for squats, the trunk tilt for bends and sit-ups, and the wrist height for jumping jacks, negated for movements that raise it. Context rules remove look-alikes such as leaning forward to sit down, and repetitions close in time form a bout, returned with its start, end, and count. The pose tool reports the facing direction, turns, movement direction, and trunk lean second by second, stating turns in words because a model misreads raw headings that wrap around at 180°. The movement tool gives the distance walked.

\begin{table}[t]
  \centering
  \caption{Tools of \sys{}, grouped by type.}
  \label{tab:tools}
  \small
  \setlength{\tabcolsep}{4pt}
  \renewcommand{\arraystretch}{1.05}
  \setlength{\aboverulesep}{0pt}
  \setlength{\belowrulesep}{0pt}
  \definecolor{grp}{HTML}{DCEFE3}
  \newcommand{\grp}[1]{\rowcolor{grp}\multicolumn{3}{l}{\rule{0pt}{2.1ex}\textbf{#1}}\\}
  \begin{tabularx}{\columnwidth}{>{\sffamily}l >{\itshape}l >{\raggedright\arraybackslash}X}
    \toprule
    \textbf{\rmfamily Tool} & \textbf{\upshape Built on} & \textbf{Returns} \\
    \midrule
    \grp{Find}
    segments & state   & total, count, longest, and spans of matches \\
    state    & state   & the state at a moment and since when \\
    events   & events  & events of a kind and their times \\
    records  & records & the records of a time range \\
    \grp{Compute}
    count    & pose   & repetitions of a movement, in bouts \\
    pose     & pose, points & per-second facing, turns, motion, lean \\
    movement & points & distance walked and area covered \\
    \grp{Summarize}
    timeline & all layers & $\le$40 periods with posture, actions, counts \\
    \grp{Look again}
    look again & mmWave LM & its answer about one or two new windows \\
    \bottomrule
  \end{tabularx}
\end{table}

\textbf{Summarize.} Open-ended questions such as ``what did he do this hour?'' need the whole hour, but the full record runs to thousands of tokens. The timeline tool splits the hour into at most 40 periods, first the sitting, lying, and on-floor events and then the active time between them by main action. Each period lists its posture, actions, counts, distance, and one sample description. On our test sequences, the timeline takes a median of 1.1k tokens, against 8.3k for the full record (medians over sequences; averaged over the test questions, the full record is 14.3k).

\textbf{Look again.} The memory keeps one sentence per 5 seconds, so finer details are lost. When the agent LLM needs one, it cuts a new 5-second window at any moment and asks the mmWave LM about it, phrasing the question in the form the mmWave LM saw in training. To compare two moments, one call asks the same question about both windows. The record tool also looks again on its own: records start on a fixed 5-second grid, so when a question asks about 5 seconds that straddle two records, the tool perceives a window aligned to the requested start.

How a tool reports also matters for a small model, which takes results literally. Each result states the time range it covers and, if truncated, where to continue. When the data has no answer, the tool says so in a normal result rather than an error, since a small model treats any error as its own mistake and keeps retrying.

\subsection{Policy Distillation}
\label{sec:distill}

\begin{figure}[t]
  \centering
  \includegraphics[width=\columnwidth]{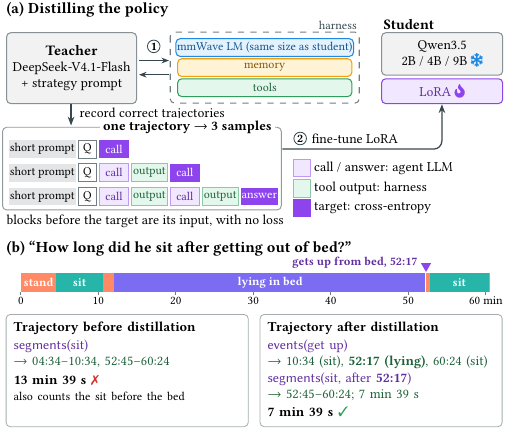}
  \caption{Policy distillation. (a) Training on one sample per agent turn. (b) Illustrative trajectories before and after distillation; tool outputs are real.}
  \label{fig:distill}
  \Description{Policy distillation. (a) Training on one sample per agent turn. (b) Illustrative trajectories before and after distillation; tool outputs are real.}
\end{figure}

The memory and tools help only if the agent LLM uses them in the right order. For the question in Fig.~\ref{fig:distill}b, adding up all the sitting in the hour gives 13 minutes; the right answer first finds when he got out of bed and then sums only the sitting after it. We model this decision process as a policy. At step $n$, the agent LLM sees the prompt $p$, the question $q$, and the history $h_{n-1} = (a_1, o_1, \ldots, a_{n-1}, o_{n-1})$, and acts:
\begin{equation}
  a_n \sim \pi(\,\cdot \mid p, q, h_{n-1}), \qquad o_n = H(a_n; M).
  \label{eq:policy}
\end{equation}
The action $a_n$ is either a set of tool calls $(f, u)$, each naming a tool $f$ from Table~\ref{tab:tools} with arguments $u$ such as a time span, or the final answer, which ends the trajectory $\tau = (a_1, o_1, \ldots, a_{N_\tau})$. The harness $H$ runs the calls on the memory $M$ and returns the tool outputs $o_n$. Small models follow such a policy unreliably, even when a strategy prompt spells it out: they answer before gathering the evidence a question needs, query the wrong time span, or call tools aimlessly until they run out of steps (\S\ref{sec:eval}).

We therefore distill the policy of a large LLM into the small one (Fig.~\ref{fig:distill}a). The teacher $\pi_{\mathrm{T}}$, DeepSeek-V4.1-Flash, answers the training questions of \bench{} with the strategy prompt $p_{\mathrm{T}}$; its correct trajectories form $\mathcal{D}$, and every agent turn in them becomes a training sample:
\begin{equation}
\begin{aligned}
  \mathcal{D} &= \big\{\tau \sim \pi_{\mathrm{T}}(\,\cdot \mid p_{\mathrm{T}}, q;\, M_s) \,:\, q \in \mathcal{Q},\ \tau \text{ correct}\big\},\\
  \mathcal{S} &= \big\{\big((p_0, q, h_{n-1}),\, a_n\big) \,:\, \tau \in \mathcal{D},\ 1 \le n \le N_\tau\big\}.
\end{aligned}
\label{eq:samples}
\end{equation}
Here $\tau \sim \pi_{\mathrm{T}}(\cdot \mid p_{\mathrm{T}}, q; M_s)$ is a trajectory generated by Eq.~\eqref{eq:policy} with the teacher policy, the prompt $p_{\mathrm{T}}$, and the memory $M_s$; $\mathcal{Q}$ is the set of training questions; and a trajectory is correct if its answer is right and it ends within the step limit. In each sample, the strategy prompt is replaced by a short prompt $p_0$ that states only the task and the answer format, so the student must learn the policy from the teacher's actions alone. The student $\pi_\theta$ is Qwen3.5 at 2B, 4B, or 9B, with frozen weights and a trainable LoRA adapter $\theta$. It minimizes the cross-entropy on the tokens of each turn:
\begin{equation}
  \mathcal{L}(\theta) = -\frac{1}{|\mathcal{S}|} \sum_{(c, a) \in \mathcal{S}} \frac{1}{|a|} \sum_{k=1}^{|a|} \log \pi_\theta\big(a_{k} \mid c, a_{<k}\big).
  \label{eq:loss}
\end{equation}
Tool outputs appear only in the context $c$ and are never predicted, so a trajectory with two tool calls and an answer yields three samples.

Training is offline. The student never calls $H$; every $o_n$ in its contexts is the teacher's recorded output, which equals what $H$ would return at inference because $H$ is deterministic on a given memory. The samples therefore depend on the memory, and the memory depends on the mmWave LM: a 2B mmWave LM misses different things than a 9B one. Hence $M_s$ in Eq.~\eqref{eq:samples} is the memory built by the mmWave LM of the same size as the student, with look-again served by that model, so the student learns where to look again given its own perception.

We keep one run per question, alternating between runs with and without look-again, and keep 80\% of the multi-turn dialogues, which leaves about 5,000 samples per student. In multi-turn dialogues, as at inference, $h_{n-1}$ keeps tool outputs only from the current and previous questions; older ones are replaced by a note.

\section{\bench{} Benchmark}
\label{sec:bench}

Existing mmWave datasets with language annotations contain only short clips. We therefore build \bench{}, the first benchmark for hour-scale reasoning over mmWave radar data: 110 sequences from 19 subjects, 60 hours in total and up to 85 minutes each.

\begin{table}[t]
  \centering
  \caption{Questions in the \bench{} test split.}
  \label{tab:bench}
  \small
  \setlength{\tabcolsep}{4pt}
  \renewcommand{\arraystretch}{1.05}
  \begin{tabularx}{\columnwidth}{@{}l r >{\raggedright\arraybackslash\itshape}X@{}}
    \toprule
    \textbf{Type} & \textbf{\#} & \textbf{\upshape Example} \\
    \midrule
    Structural         & 791 & How long did he sit before he began to squat? \\
    Semantic, anchored & 155 & How did he move right after his third rest? \\
    Semantic & 641 & What is he doing from around 10:31? \\
    Multi-turn         & 1,711 & When did his longest sit begin? $\to$ How long? \\
    Open-ended         & 155 & What did he do during this time? \\
    \bottomrule
  \end{tabularx}
\end{table}

\parahead{Sequences.} Each sequence follows a script of daily life, such as a morning of housework, an afternoon nap, or an exercise session that ends in a fall, and stays with one person in one room. Most sequences are still for most of their length, as a day at home is; the rest are dense with activity. Ground truth comes from 3D skeletons captured by an RGB-D camera (\S\ref{sec:impl}), and the window-level descriptions are generated in the same way as in mmMind~\cite{zhang2026teaching}.

\parahead{Questions.} \emph{Structural} questions ask when, how long, and how often; half take several steps, such as how many times he sat before a fall. Their answers are computed from the ground truth. \emph{Semantic} questions ask what the person did and how: within one window, across two windows, over a longer stretch, or around an event (Table~\ref{tab:bench}). The first three state the time span and so test perception alone; the last requires the agent to locate the event first. An LLM drafts them from the window descriptions as four-way multiple choice, and a draft is kept only if an LLM given the descriptions reaches the same answer, an LLM given nothing cannot guess it, and an audit finds no distractor that also fits. \emph{Multi-turn} dialogues refer back to earlier turns, reuse earlier results, push back on answers, ask about events that never happened, and ask to confirm the user's claims, keeping the agent's own earlier answers in the history. \emph{Open-ended} questions, such as summaries, are graded against key points by an LLM; durations and times are scored with small tolerances. Two reviewers checked a stratified sample of 227 test questions against a replay of the point clouds and ground-truth skeletons and confirmed the answers of 96.3\%.

\parahead{Splits.} The test set has 50 sequences from six subjects, with 1,587 single-turn questions (791 structural, 796 semantic), 391 dialogues of 1,711 turns, and 155 open-ended questions. The other subjects form the training set, which supplies the teacher trajectories for distillation, and a small development set (Appendix~\ref{app:bench}). A large LLM that sees no data answers only 23.8\% of the single-turn questions.

\section{Implementation}
\label{sec:impl}

\begin{figure}[t]
  \centering
  \includegraphics[width=0.95\columnwidth]{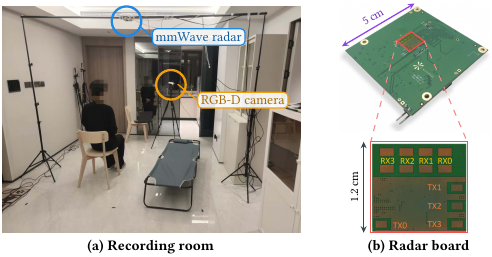}
  \caption{Data collection: (a) a recording room; (b) the radar board and its antenna-in-package chip.}
  \label{fig:impl}
  \Description{A photo of a living room where a person sits on a chair; a radar is mounted on a ceiling bar and an RGB-D camera stands on a tripod. Next to it, a radar circuit board about 5 cm wide and a close-up of its 1.2 cm antenna-in-package chip with four receive and four transmit antennas.}
\end{figure}

\parahead{Radar and data.} \bench{} is built from recordings with the same setup as mmMind~\cite{zhang2026teaching} (Fig.~\ref{fig:impl}): two commercial mmWave radars from Calterah, the 60\,GHz CAL60S244-IB as the primary device and the 77\,GHz CAL77S244-IB. Both have 4 transmitting and 4 receiving antennas and a 3.5\,GHz bandwidth, and run at 15 frames per second. Each radar is mounted on the ceiling or on a tripod for a side view. Ground-truth skeletons are extracted from an Orbbec Femto Bolt RGB-D camera, synchronized with the radar by timestamps, using the Azure Kinect Body Tracking SDK. All participants took part voluntarily, and the data collection complied with the laws and ethics regulations of our institutions.

\parahead{mmWave LM.} We keep mmMind's radar encoder, training data, and two-stage recipe~\cite{zhang2026teaching}, but replace its base model, Qwen3-8B, with Qwen3.5 at 2B, 4B, and 9B: Stage~1 trains the projector and Stage~2 adds a rank-64 LoRA adapter, with the encoder frozen. The three models reach validation losses of 0.834, 0.791, and 0.788 (Appendix~\ref{app:train}).

\parahead{Harness and agent LLM.} The harness is about 2,500 lines of Python. Teacher and students call the same tools through function calling; look-again is a separate service that batches requests to the mmWave LM. Each student is a rank-32 LoRA adapter (31M, 61M, and 80M parameters at 2B, 4B, and 9B) on the base of its paired mmWave LM, trained for one epoch (learning rate $10^{-4}$, cosine decay, batch 8, contexts up to 8k tokens). We train and evaluate on T-Head PPU accelerators with 96\,GB of memory; with the 2B base, the deployed system needs 3.2\,GB of GPU memory (\S\ref{sec:eval-efficiency}).

\begin{table*}[t]
  \centering
  \caption{Accuracy (\%) on the \bench{} test split, by agent LLM. Each Qwen3.5 agent LLM shares its base model with the mmWave LM that built the memory; DeepSeek-V4.1-Flash, a much larger model behind a cloud API, uses the 4B memory, and its \sys{} entry is the teacher. Single: single-turn questions; Multi: dialogue turns; Open: open-ended answers that pass; Avg.: their mean. Appendix~\ref{app:results} breaks these down further.}
  \label{tab:main}
  \small
  \setlength{\tabcolsep}{3.6pt}
  \newcommand{\pend}{--}
  \newcommand{\gc}{\cellcolor{black!6}}
  \begin{tabular}{@{}l cccc cccc cccc >{\columncolor{black!6}}c>{\columncolor{black!6}}c>{\columncolor{black!6}}c>{\columncolor{black!6}}c@{}}
    \toprule
    & \multicolumn{4}{c}{\textbf{Qwen3.5-2B}} & \multicolumn{4}{c}{\textbf{Qwen3.5-4B}} & \multicolumn{4}{c}{\textbf{Qwen3.5-9B}} & \multicolumn{4}{c}{\gc\textbf{DeepSeek Flash}} \\
    \cmidrule(lr){2-5} \cmidrule(lr){6-9} \cmidrule(lr){10-13} \cmidrule(l){14-17}
    \textbf{Method} & Single & Multi & Open & Avg. & Single & Multi & Open & Avg. & Single & Multi & Open & Avg. & Single & Multi & Open & Avg. \\
    \midrule
    Long-context  & 53.7 & 45.2 & 35.5 & 44.8 & 65.5 & 66.5 & 70.3 & 67.4 & 69.0 & 66.9 & 67.1 & 67.7 & 85.9 & 84.1 & 89.7 & 86.6 \\
    RAG           & 50.2 & 45.9 & 34.8 & 43.6 & 51.5 & 55.2 & 38.1 & 48.3 & 57.7 & 58.3 & 45.2 & 53.7 & 69.0 & 70.9 & 58.7 & 66.2 \\
    Generic agent & 50.0 & 43.8 & 35.5 & 43.1 & 56.0 & 55.5 & 61.3 & 57.6 & 55.7 & 53.6 & 32.9 & 47.4 & 79.8 & 75.8 & 61.3 & 72.3 \\
    \sys{}        & \textbf{87.1} & \textbf{84.1} & \textbf{90.3} & \textbf{87.2} & \textbf{88.8} & \textbf{87.9} & \textbf{94.2} & \textbf{90.3} & \textbf{90.3} & \textbf{89.0} & \textbf{96.1} & \textbf{91.8} & \textbf{90.3} & \textbf{89.4} & \textbf{92.9} & \textbf{90.9} \\
    \bottomrule
  \end{tabular}
\end{table*}

\section{Evaluation}
\label{sec:eval}

We evaluate \sys{} on \bench{} for accuracy (\S\ref{sec:eval-overall}), the role of each component (\S\ref{sec:eval-ablation}), robustness (\S\ref{sec:eval-factors}), and cost (\S\ref{sec:eval-efficiency}), followed by two case studies (\S\ref{sec:eval-case}).

\subsection{Experimental Setup}
\label{sec:eval-setup}

\parahead{Data and ground truth.} We use the test split of \bench{} (\S\ref{sec:bench}): 50 sequences from six subjects, 28.3 hours in total, with 1,587 single-turn questions, 391 dialogues of 1,711 turns, and 155 open-ended questions. Answers to structural questions are computed from the ground-truth skeletons, and answers to semantic questions come from the window-level descriptions (\S\ref{sec:bench}). The agent LLM never saw the test subjects in training.

\parahead{Baselines.} No prior work reasons over hour-scale mmWave radar data. We therefore build baselines from three common ways of answering over long inputs, all on the cascade of \S\ref{sec:motivation}, with the same base model as \sys{} at each size (2B, 4B, or 9B) and the memory built by the mmWave LM of that size.
\emph{Long-context} reads the full record in the context window, one line per window with its posture, location, detected falls, and description, with consecutive still windows merged.
\emph{RAG}~\cite{lewis2020retrieval} retrieves the 20 lines most similar to the question with BGE-M3 embeddings~\cite{chen2024bge} and presents them in time order.
The \emph{generic agent} follows agents for long videos~\cite{wang2024videoagent,fan2024videoagent}: its memory holds only the mmWave LM's description of each window with its time, which it queries through semantic search, reading by time, and look-again. It lacks the radar-derived states and events of \sys{}, and the tools that compute over them.
For reference, we also run all four methods with DeepSeek-V4.1-Flash, a much larger cloud model, on the 4B memory; Flash on \sys{} is the teacher in distillation.

\parahead{Metrics.} We report accuracy. Closed answers are correct if they match the ground truth, with small tolerances for times and durations. Open-ended answers are graded by DeepSeek-V4.1-Flash against key points.
\subsection{Overall Performance}
\label{sec:eval-overall}

\begin{figure*}[t]
  \centering
  \includegraphics[width=0.95\textwidth]{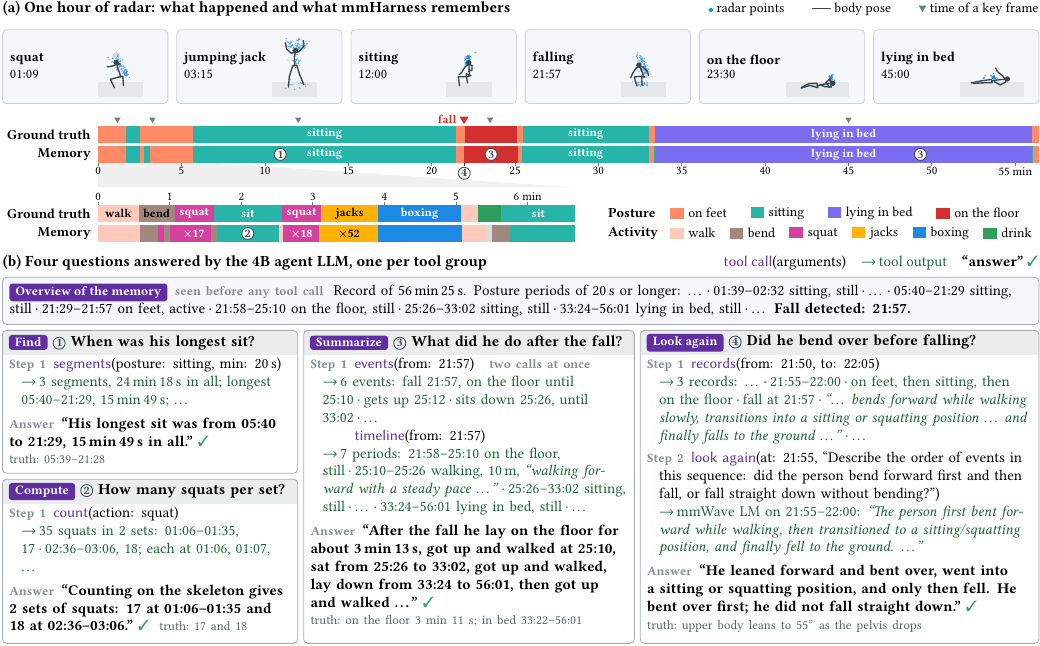}
  \caption{Qualitative results at 4B on an hour built like those of \bench{} but not part of it. (a) Key frames, and the hour as it happened and as the memory records it. (b) Four questions, one per tool group, each with the full run: overview of the memory, tool calls, tool outputs (ellipses mark cuts), and final answer.}
\label{fig:qual}
\Description{Top: six radar point clouds with body poses, above two aligned timelines of one hour, the ground truth and the memory. Bottom: four question cards with tool calls, tool outputs, and correct answers.}
\end{figure*}

\sys{} outperforms the baselines at every size (Table~\ref{tab:main}): it answers 87.1\%, 88.8\%, and 90.3\% of the single-turn questions at 2B, 4B, and 9B, 21--33 points above long-context and 33--37 points above RAG. RAG is weaker as 20 retrieved lines miss part of the evidence (\S\ref{sec:motivation}). At 4B, \sys{} reads 17$\times$ less of the memory per question (837 vs.\ 14.3k tokens).
The gains come mostly from questions whose answers must be derived across the record. At 4B, long-context answers 38.5\%, 47.6\%, and 55.2\% of the duration, count, and time questions, and \sys{} 88.8\%, 88.1\%, and 94.8\% (Table~\ref{tab:byform}), as its tools compute them; semantic questions gain 18 points.

\sys{} narrows the gap between model sizes: from 2B to 9B, long-context gains 15.3 points and \sys{} only 3.2. The 4B version trails its teacher, Flash on the same harness and memory, by 1.5 points (by type: Table~\ref{tab:types}).
On dialogues and open-ended questions, \sys{} answers 84.1\%--89.0\% of the turns and passes 90.3\%--96.1\% of the answers, against at most 66.9\% and 70.3\% for the baselines at these sizes.

\parahead{Generic agent.} The design of video agents does not carry over to radar as is. The generic agent answers 50.0\%, 56.0\%, and 55.7\% of the single-turn questions at 2B, 4B, and 9B, below long-context and 33--37 points below \sys{}: with only descriptions in memory, the agent LLM must infer postures and falls from text and add up durations itself (23.1\% of the duration questions at 4B). A much larger agent LLM does not close the gap either: Flash as a generic agent averages 72.3\% while reading 5.6$\times$ more of the memory than on \sys{} (90.9\%), and falls below long-context (86.6\%), whose record lines carry the postures and falls that \sys{} derives from the radar.

Fig.~\ref{fig:qual} shows \sys{} at 4B on an hour of exercise, rest, a fall, and a nap. The memory's posture matches the ground truth in 98.9\% of the seconds, and the count tool finds both sets of squats exactly and 52 of the 53 jumping jacks; the drinking is missed: the mmWave LM describes it as bending. The agent LLM answers the four questions, one per tool group, with one or two tool calls each.

\subsection{Ablation Study}
\label{sec:eval-ablation}

We ablate the policy, tools, and memory of \sys{} at 4B (Table~\ref{tab:ablation}); 2B and 9B follow the same trend (Table~\ref{tab:ablation-sizes}).

\parahead{Policy.} Without distillation, the base model with the same tools and look-again reaches 81.0\%, 7.8 points below the full system; the gap is 6.9 points at 9B and 25.9 at 2B, where the undistilled model answers only 52\% of the multi-step structural questions, against 93\% for the teacher. The teacher's strategy prompt does not close the gap: it makes the base model read the records but stop looking again, and accuracy stays at 79.9\%. At this size, the prompt does not replace distillation.

\begin{table}[t]
  \centering
\caption{Ablation at 4B (accuracy, \%). Rows remove components cumulatively, \emph{Memory} from the full system.}
  \label{tab:ablation}
  \small
  \setlength{\tabcolsep}{5pt}
  \begin{tabular}{@{}llccc@{}}
    \toprule
    & & Struct. & Sem. & All \\
    \midrule
    \multicolumn{2}{@{}l}{Full system} & \textbf{93.6} & \textbf{84.2} & \textbf{88.8} \\
    \midrule
    \multirow{2}{*}{\emph{Policy}} & w/o distillation           & 86.1 & 76.0 & 81.0 \\
                                   & \quad with strategy prompt & 85.8 & 74.0 & 79.9 \\
    \midrule
    \multirow{2}{*}{\emph{Tools}}  & w/o look-again             & 84.8 & 65.6 & 75.2 \\
                                   & w/o tools (full record)    & 64.9 & 66.1 & 65.5 \\
    \midrule
    \multirow{2}{*}{\emph{Memory}} & w/o descriptions           & 88.1 & 69.6 & 78.8 \\
                                   & w/o pose                   & 74.3 & 58.0 & 66.2 \\
    \bottomrule
  \end{tabular}
\end{table}

\parahead{Tools.} Removing look-again costs the base model 5.8 points, mostly on semantic questions (76.0\% to 65.6\%). Removing the tools as well, so that it reads the full record, costs another 9.7 points, all on structural questions (84.8\% to 64.9\%), whose answers the tools compute.

\parahead{Memory.} From the full system again, removing the descriptions (and with them look-again) lowers semantic accuracy from 84.2\% to 69.6\%, and removing the pose head as well lowers overall accuracy to 66.2\%, mostly on structural questions. The teacher loses alike (90.3\%, 80.5\%, 64.3\%), so the losses are not an artifact of the student's training.

\subsection{Impact of Factors}
\label{sec:eval-factors}

\begin{figure}[t]
  \centering
  \includegraphics[width=\columnwidth]{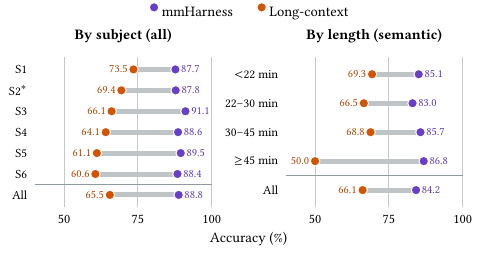}
  \caption{Accuracy at 4B by test subject (left; S2$^{*}$ is in a room unseen in training) and by sequence length on semantic questions (right).}
  \label{fig:factors}
  \Description{Two dumbbell charts comparing mmHarness and the long-context baseline at 4B. Left: for each of six test subjects, mmHarness answers 87.7 to 91.1 percent and long-context 60.6 to 73.5 percent, including the subject in the room unseen in training. Right: on semantic questions, mmHarness stays between 83.0 and 86.8 percent across four sequence-length bins, while long-context drops from about 67 percent to 50.0 percent beyond 45 minutes.}
\end{figure}

\parahead{Subjects and rooms.} The six test subjects never appear in the agent LLM's training data, and one of the three rooms, where S2 was recorded, appears only in the test set. At 4B, \sys{} answers 87.7\%--91.1\% of the questions for each subject, whereas long-context ranges from 60.6\% to 73.5\% (Fig.~\ref{fig:factors}, left). In the unseen room, \sys{} answers 87.8\%, against 87.7\% and 89.3\% in the two seen rooms.

\parahead{Sequence length.} Since longer sequences carry more structural questions, we compare the two types separately. On semantic questions (Fig.~\ref{fig:factors}, right), \sys{} stays between 83.0\% and 86.8\% at every length, whereas long-context falls from 66.5\%--69.3\% to 50.0\% beyond 45 minutes, as the few seconds a question asks about become a smaller part of the record. On structural questions, both stay roughly flat.

\subsection{Efficiency and On-Device Deployment}
\label{sec:eval-efficiency}

Home radar recordings are private, so \sys{} should run on-device rather than in the cloud. We deploy the 2B system on a consumer laptop (ASUS ROG Zephyrus G14, RTX 5060 Laptop GPU, 8\,GB) and measure, on 74 questions from three test sequences, the median time per question (including all tool calls and look-again), the time per 5-second window, and the peak GPU memory (Table~\ref{tab:efficiency}).

\parahead{Starting point.} As elsewhere, the two LMs run as adapters on one base model. This matches our server runs on 72 of the 74 questions and answers 60 correctly; these questions are harder than average (87.1\% on the full test set).

\parahead{Optimizations.} Four changes, each on top of the previous ones, cut the time per question from 12.5\,s to 3.6\,s, while the number of correct answers stays within two of 60.
(1)~\emph{One model.} We train perception and the agent policy jointly: the mmWave LM's adapter is further trained on the teacher's trajectories while replaying its own training data, so that a single adapter both understands point clouds and acts as the agent LLM. Folding it into the weights removes the adapter computation.
(2)~\emph{Fast kernels.} Three quarters of the layers use linear attention, which dedicated GPU kernels~\cite{yang2024fla} compute in parallel rather than step by step.
(3)~\emph{Cached prompt head.} Every step starts with the same instructions, tool descriptions, and overview of the memory, about 3k tokens, which we process once per sequence.
(4)~\emph{4-bit weights.} Answering one question at a time, the GPU mostly reads weights; 4-bit weights cut this to a quarter and cut peak memory to 3.2\,GB.
The deployed system needs 3.2\,GB and processes a window in 0.8\,s, six times faster than the radar produces it.

\begin{table}[t]
  \centering
  \caption{\sys{} at 2B on a laptop GPU (8\,GB). Each row adds one optimization to the row above.}
  \label{tab:efficiency}
  \small
  \setlength{\tabcolsep}{4pt}
  \begin{tabular}{@{}lcccc@{}}
    \toprule
    & \makecell{Question\\(s)} & \makecell{Window\\(s)} & \makecell{Memory\\(GB)} & \makecell{Correct\\(of 74)} \\
    \midrule
    Two adapters            & 12.5 & 1.8 & 5.7 & 60 \\
    \,+ one model           & 10.0 & 1.2 & 5.0 & 62 \\
    \,+ fast kernels        & 6.3  & 0.9 & 5.1 & 62 \\
    \,+ cached prompt head  & 5.0  & 0.9 & 5.1 & 62 \\
    \,+ 4-bit (deployed)    & \textbf{3.6} & \textbf{0.8} & \textbf{3.2} & 60 \\
    \bottomrule
  \end{tabular}
\end{table}

Because each step's input stays at 3.4k tokens in the median, mostly the cached prompt head, however long the record, the cost of a step does not grow with the length of the recording. The whole system thus fits a consumer laptop and keeps up with the radar.

\subsection{Case Studies}
\label{sec:eval-case}

\subsubsection{Daily Activity and Exercise Tracking}
\label{sec:case-exercise}

Daily activity is one of the most telling signals of health at home.
In older adults, walking distance and sitting time reflect frailty, and breaking up long sitting bouts is linked to better function~\cite{sardinha2015breaking}. Home rehabilitation prescribes exercises such as squats in sets and repetitions, but adherence goes unchecked~\cite{li2020human}. Days spent in bed or a chair can signal depression, and restless pacing is common in dementia~\cite{zheng2025promind,polin2023repetitive}. Radar tracks all of these continuously, without cameras or wearables.
From the memory alone, \sys{} turns a recording into these measures (Table~\ref{tab:activity}). Every total stays within 7\% of the ground truth, and the sedentary and exercise time within 2\%. Hours of radar thus become the few numbers a clinician or a family member would check.

\begin{table}[ht]
  \centering
  \caption{Activity totals at 4B over the 50 test sequences (28.3\,h); error is relative to the ground-truth total, computed before rounding.}
  \label{tab:activity}
  \small
  \setlength{\tabcolsep}{3.5pt}
  \begin{tabular}{@{}lrrrrrr@{}}
    \toprule
    & \makecell{Walk\\(m)} & \makecell{Sedent.\\(h)} & \makecell{Exercise\\(min)} & Squats & Jacks & Sit-ups \\
    \midrule
    \sys{}       & 8,886 & 21.8 & 90.3 & 367 & 840 & 434 \\
    Ground truth & 9,345 & 21.4 & 91.3 & 344 & 851 & 433 \\
    Error        & 4.9\% & 1.7\% & 1.2\% & 6.7\% & 1.3\% & 0.2\% \\
    \bottomrule
  \end{tabular}
\end{table}
\subsubsection{A Day of Real Recording}
\label{sec:case-day}

\begin{figure}[ht]
  \centering
  \includegraphics[width=\columnwidth]{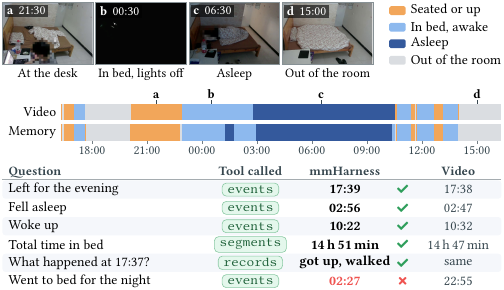}
  \caption{A day of real recording. Top: video frames. Middle: states from the video and from the memory. Bottom: six answers of \sys{}.}
  \label{fig:day}
  \Description{Top: four video frames at 21:30, 00:30, 06:30 and 15:00 showing the resident at the desk, in bed in the dark, asleep, and the empty room. Middle: two colored bands over 24 hours, from the video and from the memory, with nearly the same segments of seated or up, in bed awake, asleep, and out of the room. Bottom: six questions with the tool the agent called, its answer and the answer from the video: left for the evening 17:39 against 17:38, fell asleep 02:56 against 02:47, woke up 10:22 against 10:32, total time in bed 14 hours 51 minutes against 14 hours 47 minutes, got up and walked at 17:37, and a wrong bedtime of 02:27 against 22:55.}
\end{figure}

A home deployment runs around the clock, and most of a day is stillness, during which a still body returns almost no radar points. To see how \sys{} holds up, we ran it at 4B on a 24-hour recording of one resident in a bedroom, with a camera as the ground truth (Fig.~\ref{fig:day}). We adapted the harness lightly to this setting. Only the 5-second windows with enough radar frames (3\% of the day) pass through the pose head and the mmWave LM; the rest are recorded as still, at the last known place and posture. With the bed marked on the floor plan, the memory also gains two events: leaving the room, when a resident last seen standing is followed by radar silence, and sleep, taken as half an hour or more in bed with almost no radar frames.

The memory agrees with the video for 95.4\% of the day. On 42 questions with answers taken from the video, the agent LLM answers 37; Fig.~\ref{fig:day} shows six. Leaving and returning match the video within three minutes. Sleep is a proxy on both sides, a long motionless stretch for the radar and phone off to sitting up in the video; the two agree within about ten minutes. In the dark (Fig.~\ref{fig:day}b) the camera sees only a phone screen, while the radar still places the resident in bed. The five errors share one cause: stray windows whose points fall off the bed split the night into several stays, and the agent takes the longest as the bedtime. With light adaptation, \sys{} thus largely recovers a resident's daily rhythm from mmWave data.

\section{Related Work}
\label{sec:related}

\parahead{Wireless sensing.}
Wireless signals sense people without cameras or wearables, through mmWave~\cite{zhang2026pathclean,liu2024hydra,yuan2026octonet,qian2025toward,wang2026rf,zheng2024enhancing,yang2026removing,chen2024metabioliq}, Wi-Fi~\cite{li2017indotrack,hou2026take,chi2024rf,li2024practical,qian2018widar2,zhang2021widar3,ji2026neuro,wang2016lifs,zheng2016smokey,ji2023construct,wang2025freebfi}, LoRa~\cite{ren2024demeter,xie2025cross}, RFID~\cite{wang2020soil,dong2026rf,sun2024rf,xie2019tagtag,jin2024fine}, acoustic~\cite{wang2025ram,wang2026listening,wang2016device,li2025ultraposer,yang2025leakyfeeder}, and UWB~\cite{xu2026uwdoor,wang2025umusic,zheng2021more} signals. Applications span vital signs~\cite{chen2021movi,zhao2016emotion}, activity recognition~\cite{xie2024universal,ge2024towards,chen2021rf,wang2025towards,xiao2021onefi,ji2022sifall}, tracking~\cite{mehrotra2024hydra,pallaprolu2024crowd,gong2018roarray,wu2026sray,li2025rethinking},  imaging~\cite{lai2024enabling,li2026twinfocus,sun2026muldar,zhao2026grade}, and vibration~\cite{guo2026attacking,jiang2020mmvib}.

\parahead{mmWave human sensing.}
Costing only a few dollars, mmWave radars sense people at home~\cite{zhang2026mmubisense,zhang2024local,zhang2025mmrotation} without cameras and regardless of lighting. At a small scale, they capture micro-motion such as vital signs~\cite{zheng2020v2ifi,zhang2025breaking,RobustVital,cai2026rf,chang2024mmecare,chang2026dailybeat,zhang2026chest,zhu2026polypulse,zhu2026measuring} and eye movement~\cite{ma2025mmet,ma2026design}. At a large scale, they follow macro-motion, tracking where people move~\cite{kong2022m3track}, estimating their pose and mesh~\cite{xue2021mmmesh,xue2022m4esh,duan2025argus,zhang2026mupose,shi2026effipose,duan2026embodied}, and recognizing their activities~\cite{singh2019radhar,nirmal2025improving,zhang2023ltfall}.

{\emergencystretch=1.5em \parahead{Language models and agents.}
Recent work aligns mmWave and other sensing data with language~\cite{zhang2026towards,yin2026queryable}, for zero-shot activity recognition~\cite{cao2024mmclip,hong2025llm4har,guo2026mmlm}, data synthesis~\cite{chen2023rf,yan2025mmexpert,yan2026llm}, and describing human motion~\cite{lai2026radarllm,zhou2026holollm,zhang2026teaching}, and benchmarks how well language models read mmWave data~\cite{shin2026can}; agentic~\cite{han2026ragent,he2026radaragent} and health-oriented systems~\cite{zheng2025promind,ji2026physical} reason over such outputs. Those built on mmWave work on seconds of radar data, not hours. Beyond sensing, language agents handle long inputs such as hour-long videos~\cite{wang2024videoagent,fan2024videoagent} with tools~\cite{yao2022react,schick2023toolformer,gao2023pal} and external memory~\cite{packer2023memgpt}, as long contexts~\cite{liu2024lost,hsieh2024ruler} and retrieval~\cite{lewis2020retrieval} fall short. \sys{} is the first to bring hour-scale reasoning to mmWave radar.\par}

\section{Discussion}
\label{sec:discussion}

\parahead{Toward 24/7 health monitoring.} The 24-hour recording (\S\ref{sec:case-day}) is a feasibility study, and monitoring over weeks or months will require the harness to evolve further, for example to summarize and compress older memory. In future work, we will also add vital signs from the same radar~\cite{zhang2024monitoring,RobustVital,zhang2026dubcg} to the memory as another layer, so that the agent answers questions such as when the heart rate peaked at night, and summarize daily habits over weeks into reports for caregivers and clinicians. Such reports would reveal slow changes that no single day shows, such as more time in bed or more broken sleep.

\parahead{Multiple residents.} The harness is designed around the point cloud of one person. It already supports several residents by separating their point clouds first, through clustering and tracking, and building one memory per person, but this fails when people come close together and their points merge, or leave and return and must be matched again. Native multi-person support, in which the memory and tools reason about several people jointly, is our future work.

\parahead{Verification and reinforcement learning.} \sys{} grounds its answers but does not verify them, so errors in the memory pass through, as when summaries repeat actions the mmWave LM misrecognized. In future work, the agent LLM will cite the time spans each answer rests on, so that a verifier can check them against the memory. Beyond verification, answers with ground truth, such as times, durations, and counts, can serve as rewards for reinforcement learning, letting the agent LLM learn from its own outcomes rather than only imitate its teacher.

\section{Conclusion}
\label{sec:conclusion}

We presented mmHarness, the first mmWave sensing harness that enables hour-scale human behavior reasoning from short-window perception.
By organizing what the mmWave LM perceives into a layered memory, computing answers with grounded tools that look again when needed, and distilling the planning policy of a large LLM, mmHarness extends mmWave sensing from seconds to hours with small agent LLMs that run on local hardware.

\bibliographystyle{ACM-Reference-Format}
\bibliography{mmHarness}

\appendix
\raggedbottom
\setlength{\textfloatsep}{12pt plus 2pt minus 2pt}
\setlength{\dbltextfloatsep}{12pt plus 2pt minus 2pt}

\section{\bench{} Details}
\label{app:bench}

Table~\ref{tab:splits} gives the splits of \bench{}.

\begin{table}[h]
  \centering
  \caption{Splits of \bench{}. The development set comes from training subjects and is used to tune prompts and rules.}
  \label{tab:splits}
  \footnotesize
  \setlength{\tabcolsep}{3.5pt}
  \begin{tabular}{@{}lrrrrrr@{}}
    \toprule
    & Seq. & Subj. & Hours & \makecell{Single-turn\\(struct./sem.)} & \makecell{Dialogues\\(turns)} & Open \\
    \midrule
    Train & 51 & \multirow{2}{*}{13} & 28.5 & 2,333 / 711 & 394 (1,678) & 158 \\
    Dev   & 9  &                     & 3.7  & 141 / 109   & 75 (322)    & -- \\
    Test  & 50 & 6                   & 28.3 & 791 / 796   & 391 (1,711) & 155 \\
    \bottomrule
  \end{tabular}
\end{table}

\parahead{Questions.} Structural questions are generated from the ground truth by templates. Half are basic (safety, status, routine, activity, presence of an action); the rest take several steps, covering temporal reasoning (e.g., how often he sat before a fall), spatial reasoning (whether two places are the same), details within seconds (which way he turned), and alerts (whether he stayed on the floor for over three minutes). Semantic drafts are kept only if an LLM given the descriptions reaches the same answer, an LLM given nothing fails under two option orders, and an audit finds no other option that fits; about half of the drafts fail the second test. Dialogues follow one thread over 3--7 turns (a fall, rests, exercise, a coarse-to-fine summary, recall of earlier results, or checks) or, for semantic dialogues, walk forward through four consecutive windows.

\parahead{Scoring.} Times are scored within 15 or 20\,s of the truth by question type, durations within $\pm\max(20\,\mathrm{s}, 15\%)$, distances within $\pm\max(0.5\,\mathrm{m}, 25\%)$, and counts exactly, except repetition counts, which allow a small tolerance. An open-ended answer passes if it covers at least 80\% of the key points and states nothing false.

\section{Memory and Tool Rules}
\label{app:rules}

Table~\ref{tab:rules} lists the rules of \S\ref{sec:memory} and \S\ref{sec:tools}. Heights are relative to the standing height $\bar z$, the median of the highest 17 seconds of pelvis height after dropping the top two.

\begin{table}[h]
  \centering
  \caption{Rules of the memory and tools.}
  \label{tab:rules}
  \footnotesize
  \setlength{\tabcolsep}{3pt}
  \begin{tabularx}{\columnwidth}{@{}l >{\raggedright\arraybackslash}X@{}}
    \toprule
    Posture & on floor if pelvis $<0.29\bar z$; lying if trunk tilt $\ge 65^\circ$ and pelvis $<0.62\bar z$ (bending if higher); standing if pelvis $\ge 0.80\bar z$; else sitting \\
    Moving & mean joint displacement over 1\,s $>0.05$\,m \\
    Jitter & a posture shorter than 3\,s between two equal ones is absorbed; equal postures 5\,s apart are joined unless the pelvis rises above $0.85\bar z$ in between \\
    Events & sitting, lying, on floor: $\ge 20$\,s; getting up: end of such an event followed by standing \\
    Fall & pelvis drops $\ge 0.4$\,m within 3\,s, reaches the floor within 5\,s, and stays there 5 of the next 8\,s \\
    Squat & pelvis below $0.78\bar z$, reaching $0.68\bar z$, 0.5--5\,s; $\ge 4$ within 6\,s form a bout \\
    Bend & trunk tilt above $40^\circ$, reaching $55^\circ$, 0.4--8\,s, standing before and after \\
    Jumping jack & wrists above shoulders, reaching 0.15\,m, 0.2--1.5\,s; $\ge 4$ within 1.5\,s \\
    Sit-up & on the floor, trunk tilt from $\ge 60^\circ$ to below $55^\circ$, reaching $40^\circ$, 0.4--10\,s; $\ge 3$ within 15\,s \\
    Limits & records: 40 lines per call; pose: 30\,s per call; timeline: 40 periods; look-again on a record request of $\le 6$\,s off the 5-second grid; 6 steps per question \\
    \bottomrule
  \end{tabularx}
\end{table}

\begin{table*}[t]
  \centering
  \caption{Breakdown of Table~\ref{tab:main}. Single-turn questions by kind (791 structural, 796 semantic); structural questions by answer form (169 durations, 42 counts, 116 times, 220 yes/no); dialogues with all turns correct (391).}
  \label{tab:byform}
  \footnotesize
  \setlength{\tabcolsep}{6pt}
  \newcommand{\pend}{--}
  \begin{tabular}{@{}ll cc cccc c@{}}
    \toprule
    & & \multicolumn{2}{c}{\textbf{Single-turn}} & \multicolumn{4}{c}{\textbf{Structural by answer}} & \textbf{Multi-turn} \\
    \cmidrule(lr){3-4} \cmidrule(lr){5-8} \cmidrule(l){9-9}
    \textbf{Agent LLM} & \textbf{Method} & Struct. & Sem. & Duration & Count & Time & Yes/no & Dialogue \\
    \midrule
    \multirow{4}{*}{Qwen3.5-2B}
      & Long-context  & 47.2 & 60.3 & 22.5 & 23.8 & 39.7 & 70.0 & 6.4 \\
      & RAG           & 43.5 & 56.8 & 13.6 & 38.1 & 37.9 & 59.5 & 5.4 \\
      & Generic agent & 39.9 & 59.9 & 8.3 & 11.9 & 37.9 & 60.5 & 9.2 \\
      & \sys{}        & 91.3 & 82.9 & 86.4 & 83.3 & 85.3 & 95.9 & 51.7 \\
    \specialrule{\lightrulewidth}{2pt}{2pt}
    \multirow{4}{*}{Qwen3.5-4B}
      & Long-context  & 64.9 & 66.1 & 38.5 & 47.6 & 55.2 & 80.9 & 21.5 \\
      & RAG           & 54.4 & 48.6 & 29.6 & 35.7 & 44.0 & 75.9 & 10.2 \\
      & Generic agent & 47.9 & 64.1 & 23.1 & 23.8 & 35.3 & 65.0 & 16.1 \\
      & \sys{}        & 93.6 & 84.2 & 88.8 & 88.1 & 94.8 & 96.4 & 62.1 \\
    \specialrule{\lightrulewidth}{2pt}{2pt}
    \multirow{4}{*}{Qwen3.5-9B}
      & Long-context  & 68.5 & 69.5 & 42.6 & 52.4 & 67.2 & 83.2 & 21.2 \\
      & RAG           & 63.3 & 52.1 & 35.5 & 59.5 & 64.7 & 80.5 & 14.3 \\
      & Generic agent & 42.6 & 68.7 & 8.9 & 21.4 & 37.9 & 68.2 & 13.8 \\
      & \sys{}        & 94.4 & 86.2 & 88.8 & 88.1 & 95.7 & 98.6 & 65.2 \\
    \specialrule{\lightrulewidth}{2pt}{2pt}
    \multirow{4}{*}{DeepSeek Flash}
      & Long-context  & 87.5 & 84.3 & 74.0 & 92.9 & 94.0 & 92.3 & 51.9 \\
      & RAG           & 75.1 & 62.9 & 56.8 & 88.1 & 86.2 & 84.1 & 35.0 \\
      & Generic agent & 76.7 & 82.8 & 68.0 & 76.2 & 75.0 & 83.6 & 40.4 \\
      & \sys{}        & 94.9 & 85.7 & 89.9 & 88.1 & 96.6 & 98.2 & 66.8 \\
    \bottomrule
  \end{tabular}
\end{table*}

\section{Training Details}
\label{app:train}

\begin{figure}[h]
  \centering
  \includegraphics[width=\columnwidth]{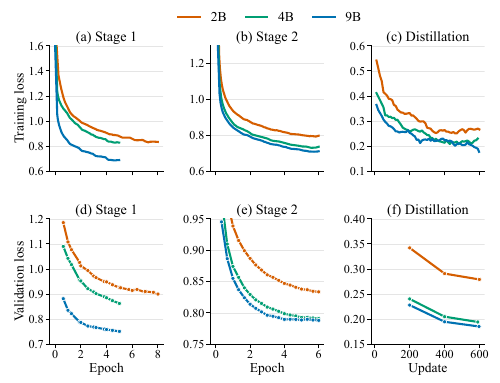}
  \caption{Training loss (top, moving average) and validation loss (bottom) of the mmWave LM's two stages and of distillation.}
  \label{fig:loss}
  \Description{Six line charts of loss at 2B, 4B and 9B. Stage 1 validation loss falls to 0.90, 0.86 and 0.75 over 5 to 8 epochs; Stage 2 falls to 0.83, 0.79 and 0.79 over 6 epochs; distillation held-out loss falls to 0.28, 0.19 and 0.19 over about 600 updates.}
\end{figure}

\parahead{mmWave LM.} We train on mmMind's 25,119 training and 1,356 validation windows~\cite{zhang2026teaching}. Stage~1 trains the projector for 5 epochs (8 at 2B) with learning rate $10^{-3}$ and texts up to 512 tokens. Stage~2 adds a LoRA adapter (rank 64, $\alpha=128$, dropout 0.05) on all attention, linear-attention, and MLP projections and trains for 6 epochs with learning rates $5\times10^{-5}$ for the projector and $2\times10^{-5}$ for LoRA, at 32 samples per step (Fig.~\ref{fig:loss}a,b,d,e).

\parahead{Agent LLM.} The teacher answers the training questions with its strategy prompt, single-turn and dialogue questions each with and without look-again (87.9\% and 86.8\% of single-turn questions at 4B), and the 158 open-ended questions. We keep correct trajectories that end within six steps, one run per question, alternating between the runs with and without look-again, and 80\% of the dialogues, and balance structural and semantic samples, which leaves 5,078, 5,030, and 5,042 samples at 2B, 4B, and 9B, with a median of about 3k tokens and at most 8k. We hold out 100 samples and train for one epoch (about 600 updates of 8 samples, 5\% warm-up; Fig.~\ref{fig:loss}c,f).

\parahead{One model.} For deployment (\S\ref{sec:eval-efficiency}), we continue training the 2B mmWave LM's adapter: each update combines 8 agent samples with 32 replayed Stage~2 samples, with equal loss weights, for 599 updates at learning rate $10^{-4}$. The perception validation loss rises from 0.834 to 0.865 and the agent's held-out loss reaches 0.267, while the description accuracy (85.0\% vs.\ 85.2\%) and single-turn accuracy with look-again (87.1\% vs.\ 86.8\%) barely change.

\section{Additional Results}
\label{app:results}

\parahead{Structural questions by answer form.} Table~\ref{tab:byform} breaks Table~\ref{tab:main} down by question kind and answer form, and reports the share of dialogues with all turns correct.

\parahead{Ablation at all sizes.} Table~\ref{tab:ablation-sizes} repeats the policy and tool rows of Table~\ref{tab:ablation} at 2B and 9B. At 2B, the undistilled model barely looks again (0.05 calls per question), so removing look-again changes little.

\begin{table}[H]
  \centering
  \caption{Ablation at all sizes (single-turn accuracy, \%).}
  \label{tab:ablation-sizes}
  \footnotesize
  \begin{tabular}{@{}lccc@{}}
    \toprule
    & 2B & 4B & 9B \\
    \midrule
    Full system              & 87.1 & 88.8 & 90.3 \\
    w/o distillation         & 61.2 & 81.0 & 83.4 \\
    w/o look-again           & 62.3 & 75.2 & 75.9 \\
    w/o tools (full record)  & 53.7 & 65.5 & 69.0 \\
    \bottomrule
  \end{tabular}
\end{table}

\begin{table}[!t]
  \centering
  \caption{Accuracy (\%) by question type (\S\ref{sec:bench}), with look-again. S: student; T: teacher.}
  \label{tab:types}
  \footnotesize
  \setlength{\tabcolsep}{3pt}
  \begin{tabular}{@{}lr cc cc cc@{}}
    \toprule
    & & \multicolumn{2}{c}{2B} & \multicolumn{2}{c}{4B} & \multicolumn{2}{c}{9B} \\
    \cmidrule(lr){3-4} \cmidrule(lr){5-6} \cmidrule(lr){7-8}
    & \# & S & T & S & T & S & T \\
    \midrule
    \multicolumn{8}{@{}l}{\emph{Semantic, single-turn}} \\
    One window      & 422 & 88.2 & 89.3 & 90.0 & 89.6 & 90.0 & 90.5 \\
    Two windows     & 157 & 74.5 & 81.5 & 72.6 & 80.3 & 80.3 & 84.7 \\
    Stretch         & 62  & 79.0 & 82.3 & 80.6 & 83.9 & 77.4 & 87.1 \\
    Around an event & 155 & 78.7 & 79.4 & 81.3 & 81.3 & 85.2 & 79.4 \\
    \midrule
    \multicolumn{8}{@{}l}{\emph{Dialogue turns}} \\
    Refers back     & 1,016 & 79.2 & 84.4 & 82.9 & 85.1 & 84.5 & 86.8 \\
    Earlier result  & 110 & 96.4 & 96.4 & 96.4 & 96.4 & 96.4 & 96.4 \\
    Pushback        & 50  & 96.0 & 100 & 100 & 100 & 100 & 100 \\
    False premise   & 50  & 72.0 & 98.0 & 90.0 & 96.0 & 98.0 & 98.0 \\
    User claim      & 50  & 76.0 & 94.0 & 96.0 & 98.0 & 90.0 & 94.0 \\
    \bottomrule
  \end{tabular}
\end{table}

\parahead{Question types.} Table~\ref{tab:types} breaks down semantic questions and dialogue turns. The student matches the teacher within one window and around an event, and in dialogues on turns answered by earlier results and on pushback; it trails on two windows and stretches and, at 2B, on false premises and user claims.

\hypersetup{pdfauthor={Duo Zhang, Zhehui Yin, Jianyu Sun, Zheyan Li, Xusheng Zhang, Hongliu Yang, Zhaoxin Chang, Yaxiong Xie, Haotong Qin, Tommaso Polonelli, Daqing Zhang, Michele Magno}}
\end{document}